\documentclass[10pt,twocolumn,letterpaper]{article}
\usepackage{wacv}  
\usepackage{multirow}
\usepackage{graphicx}
\usepackage[table]{xcolor}
\usepackage{pifont}

\usepackage{amsmath,amssymb}
\usepackage{booktabs}
\usepackage{algorithm}
\usepackage{algpseudocode}
\usepackage{caption}
\usepackage{subcaption}
\usepackage{bm}
\usepackage{url}

\newcommand{\xmark}{\ding{55}}
\newcommand{\best}{\cellcolor{green!20}}
\newcommand{\sbest}{\cellcolor{orange!20}}

\definecolor{wacvblue}{rgb}{0.21,0.49,0.74}
\usepackage[pagebackref,breaklinks,colorlinks,allcolors=wacvblue]{hyperref}

\def\wacvPaperID{221} 
\def\confName{WACV}
\def\confYear{2027}

\title{HandsInMotion: Anatomy-Guided Diffusion for Text- and Body-Conditioned 3D Hand Motion Synthesis}

\author{
Omar Ikne, Hazem Wannous, Benjamin Allaert\\
IMT Nord Europe, Institut Mines-Télécom, Univ. Lille,
Centre for Digital Systems, F-59000 Lille, France\\
{\tt\small \{omar.ikne,hazem.wannous,benjamin.allaert\}@imt-nord-europe.fr}\\
\url{https://o-ikne.github.io/HandsInMotion/}
}

\begin{document}
\twocolumn[{%
    \renewcommand\twocolumn[1][]{#1}
    \maketitle
    
    \vspace{-3em} 
    
    \begin{center}
        \includegraphics[width=.95\textwidth, keepaspectratio]{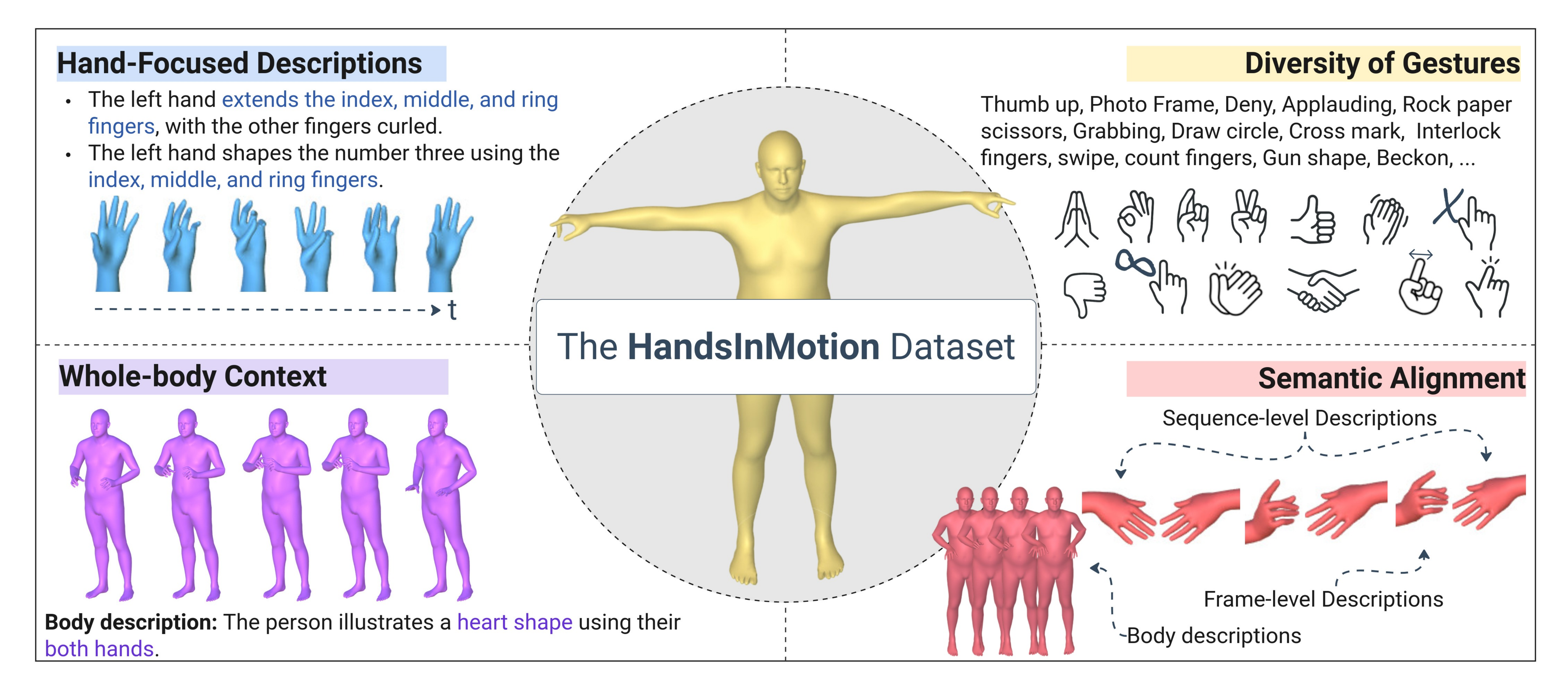}
        
        \vspace{-1.5em} 
        
        \captionof{figure}{%
            \textbf{HandsInMotion} captures the diversity of bimanual gestures
            through hand-centric articulation descriptions, whole-body motion
            context, and temporally aligned semantic annotations at both
            sequence and frame levels.
        }%
        \label{fig:teaser}
    \end{center}
    
}]

\maketitle
\begin{abstract}
Synthesizing expressive and anatomically plausible hand motion from natural language remains challenging due to limited hand-centric motion data and the lack of anatomical priors in generative models. We present \textbf{HandsInMotion}, a motion capture dataset for text- and body-conditioned bimanual gesture synthesis, comprising 6,610 sequences from 30 subjects captured at 120 Hz across 84 everyday gestures. It provides whole-body context, sequence-level descriptions, and fine-grained frame-level annotations of finger articulation and hand configuration. Building on this resource, we introduce an anatomy-guided diffusion framework that incorporates parent--child relationships, joint-angle limits, and bone-length consistency directly into the noisy training states through a timestep-dependent anatomical projection, avoiding post-hoc correction. Extensive experiments demonstrate improved anatomical consistency while maintaining strong text--motion alignment. 
\end{abstract}    
\section{Introduction}
\label{sec:intro}

\begin{table*}[t]
  \fontsize{9pt}{9pt}\selectfont
  \centering
  \begin{tabular}{@{}llccccccc@{}}
    \toprule
    \multirow{2}{*}{Focus} & \multirow{2}{*}{Dataset} & 
    \multicolumn{3}{c}{\textbf{Motion Data}} & 
    \multicolumn{4}{c}{\textbf{Annotations}} \\
    \cmidrule(lr){3-5} \cmidrule(lr){6-9}
    & & Clips & Modality & Hand Std & Classes & Vocab size & Text Granularity & \#Text/Seq \\
    \midrule
    \multirow{3}{*}{\textbf{Body-centric}} 
      & EgoBody~\cite{zhang2022egobody} & 125 & mRGB & 0.316 & 5 & \xmark & \xmark & - \\
      & BEAT~\cite{liu2022beat} & 2508 & MoCap & 0.076 & 19 & \xmark & \xmark & - \\
      & Motion-X~\cite{lin2023motion} & 81,100 & Mixed & 0.186 & - & 2,898 & Frame & 1 \\
    \midrule
    \multirow{3}{*}{\textbf{Hand-centric}} 
      & GRAB~\cite{taheri2020grab} & 1334 & MoCap & 0.675 & 29 & \xmark & \xmark & - \\
      & BOTH57M~\cite{zhang2024both2hands} & 1384 & mRGB & 0.422 & \xmark & 4,140 & Seq & 3 \\
      & \textbf{HandsInMotion (Ours)} & 6610 & MoCap & 0.473 & \textbf{84} & \textbf{5,290} & \textbf{Seq+Frame} & \textbf{6} \\
    \bottomrule
  \end{tabular}
  \vspace{-0.15cm}
  \caption{
    \textbf{Comparison of full-body motion datasets featuring bimanual hand movements.} 
    Body-focused datasets provide large-scale motion but limited hand-specific annotations, while existing hand-focused datasets offer finer hand articulation with more limited linguistic coverage or scale. HandsInMotion combines MoCap-based whole-body motion, bimanual hand articulation with high motion diversity (Hand Std), diverse gestures, and sequence- and frame-level language annotations.
  }
  \label{tab:comparison}
  \vspace{-0.4cm}
\end{table*}

Human hands are central to communication, manipulation, and social interaction, with expressive gestures relying on fine-grained finger articulation and bimanual coordination \cite{giachetti2026using,foteinos2026visual,ikne2024skeleton}. Synthesizing hand motion is important for animation, embodied agents, and immersive systems~\cite{zhu2023human,cen2024generating,li2025m,giachetti2026using}. Yet generating sequences that are semantically aligned, body-coordinated, and anatomically valid remains challenging.

Recent advances in text-driven motion synthesis have produced impressive results for full-body human motion~\cite{tevet2022human,jiang2023motiongpt,zhang2024motiondiffuse}. Large-scale datasets such as HumanML3D~\cite{guo2022generating} and Motion-X~\cite{lin2023motion} have enabled models to learn mappings between natural language and human movement. However, hand articulation is often represented with substantially lower fidelity, while fine-grained semantic annotations of finger and hand configurations remain scarce. This limitation is particularly restrictive for gesture-centric applications, where subtle finger articulation and coordinated bimanual motion are essential for both perceptual realism and semantic interpretation.

Hand motion presents challenges beyond those encountered in conventional body-motion. The hand contains a highly articulated kinematic hierarchy with numerous degrees of freedom and strong parent--child dependencies. Joint-angle limits and subject-specific bone lengths further constrain the space of plausible configurations, such that small violations can produce visibly unnatural poses. Moreover, hand motion is tightly coupled with the surrounding body: gestures depend on arm posture, torso orientation, and whole-body dynamics, making isolated hand generation insufficient for realistic motion synthesis~\cite{zhang2024both2hands,ng2021body2hands}.

Recent approaches have therefore explored hand motion synthesis conditioned on language and body motion~\cite{zhang2024both2hands}. However, progress remains limited by dataset coverage and anatomical modeling. Hand-centric datasets such as GRAB~\cite{taheri2020grab}, HOI~\cite{peng2025hoi}, and BOTH57M~\cite{zhang2024both2hands} differ substantially in their motion scale, linguistic coverage, and annotation granularity (Table~\ref{tab:comparison}). While RGB-based motion estimation can introduce errors due to occlusion and pose estimation noise. Consequently, existing resources provide limited support for learning expressive bimanual gestures with temporally localized semantic annotations and whole-body context. Moreover, standard generative models do not explicitly model hand anatomy, often producing semantically plausible motion with inconsistent bone lengths, joint-limit violations, or other implausible configurations.

These observations motivate two complementary requirements for high-quality motion synthesis: \emph{rich data} capturing fine-grained hand articulation with semantic and body context, and \emph{anatomically informed generation} that constrains the motion space during synthesis. We address both through a unified dataset and modeling framework.

\paragraph{Contributions.}
We make the following contributions:
\begin{itemize}
    \item \textbf{HandsInMotion Dataset.}
    A MoCap dataset of 6{,}610 bimanual sequences from 30 subjects across 84 everyday gestures, combining whole-body motion, fine-grained hand articulation, and sequence- and frame-level language annotations.

    \item \textbf{Anatomy-Aware Diffusion.}
    A diffusion framework incorporating parent--child relationships, joint-angle limits, and bone-length consistency into generation, promoting anatomically plausible and temporally coherent motion without post-hoc correction.

    \item \textbf{Evaluation.}
    Comprehensive evaluations of motion quality, anatomical consistency, and text--motion alignment demonstrating improved plausibility while preserving semantic alignment.
\end{itemize}

\section{Related Work}
\label{sec:related_work}

\subsection{Human Motion Generation}

Text-driven human motion generation has evolved from action-specific synthesis to diverse free-form motion generation with transformer- and diffusion-based models. Early approaches such as Text2Action~\cite{ahn2018text2action} and Language2Pose~\cite{ahuja2019language2pose} explored text-conditioned synthesis, while recent methods including MDM~\cite{tevet2022human}, MotionDiffuse~\cite{zhang2024motiondiffuse}, MotionFix~\cite{athanasiou2024motionfix}, and MotionGPT~\cite{jiang2023motiongpt} substantially improve motion diversity and text--motion alignment. Despite these advances, general-purpose text-to-motion models remain primarily focused on body-level motion, with limited control over fine-grained hand articulation.

Recent work has begun to address language- and body-conditioned hand generation. Body2Hands~\cite{ng2021body2hands} predicts hand motion from body dynamics, while BOTH2Hands~\cite{zhang2024both2hands} jointly leverages text and body context for bimanual motion generation. HandDiffuse~\cite{lin2025handdiffuse} explores controllable diffusion-based generation of interacting hands, and HandMDM~\cite{bensabath2025text} enables text-driven 3D hand motion generation from large-scale sign-language data. However, these methods do not explicitly incorporate hand-specific anatomical constraints into the generative process, leaving biomechanical plausibility largely implicit.

\subsection{Hand Motion Datasets}

Existing motion datasets provide complementary but incomplete resources for hand motion synthesis. Body-centric datasets such as AMASS~\cite{mahmood2019amass}, BABEL~\cite{BABEL:CVPR:2021}, and Motion-X~\cite{lin2023motion} offer diverse motion and language supervision but limited hand-specific annotations. Conversely, hand-centric datasets such as InterHand2.6M~\cite{moon2020interhand2}, Re:InterHand~\cite{moon2023dataset}, and HandDiffuse12.5M~\cite{lin2025handdiffuse} provide detailed bimanual motion but generally lack rich language and whole-body context. Sign-language datasets such as SignAvatars~\cite{yu2024signavatars} and BOBSL3DT~\cite{bensabath2025text} provide fine-grained articulation and semantic supervision, but focus primarily on signing rather than generic expressive gestures.

BOTH57M~\cite{zhang2024both2hands} combines finger-level motion captured from mRGB, body dynamics, and textual descriptions for bimanual generation. HandX~\cite{zhang2026handx} advances scalable bimanual motion generation with MoCap data, fine-grained semantic annotations, and hand-specific evaluation, but lacks whole-body context. HandsInMotion complements these efforts with MoCap-captured bimanual motion, whole-body context, and sequence-level descriptions together with automatically derived fine-grained frame-level semantic annotations for expressive everyday gestures.

\subsection{Biomechanical Priors for Motion Generation}
Anatomical and physical priors have been incorporated into motion learning through optimization, learned pose priors, and physics-based refinement~\cite{shimada2020physcap,christen2022d,tiwari2022pose,dang2024momanifold}. For articulated hands, prior work has explored hierarchical modeling, anatomical regularization, and contact-aware objectives~\cite{liu2021han,wu2024fastgrasp,ikne2025ag}. Physics-guided diffusion further incorporates physical constraints during generation, including PhysDiff~\cite{yuan2023physdiff} and ReinDiffuse~\cite{Han_2025_WACV}. Recent hand-specific approaches apply physical priors to diffusion-based motion recovery~\cite{zhang2025diffusion,Ismayilzada_2026_CVPR}. However, these methods primarily address physical refinement or motion recovery rather than text- and body-conditioned synthesis of bimanual gestures.

Our approach incorporates hand-specific anatomical constraints directly into a conditional diffusion model, explicitly modeling parent--child relationships, joint-angle limits, and bone-length constraints during training. This encourages anatomically plausible bimanual motion without post-hoc correction or an external physics simulator.
\section{The HandsInMotion Dataset}
\label{sec:dataset}

We introduce \textbf{HandsInMotion}, a high-fidelity dataset for \textit{text-driven hand motion generation}. It addresses two gaps in prior work: (i) limited temporally dense hand kinematics with sequence- and frame-level language, and (ii) limited whole-body context in hand-centric datasets. HandsInMotion contains \textbf{6,610} whole-body sequences from \textbf{30 subjects}, totaling over \textbf{32.6\,M frames} across \textbf{84 gesture classes}, with sequence- and frame-level textual annotations for semantic alignment and temporal grounding.

\subsection{Data Capturing Setup} 

\begin{figure}
    \centering
    \includegraphics[width=1.\columnwidth]{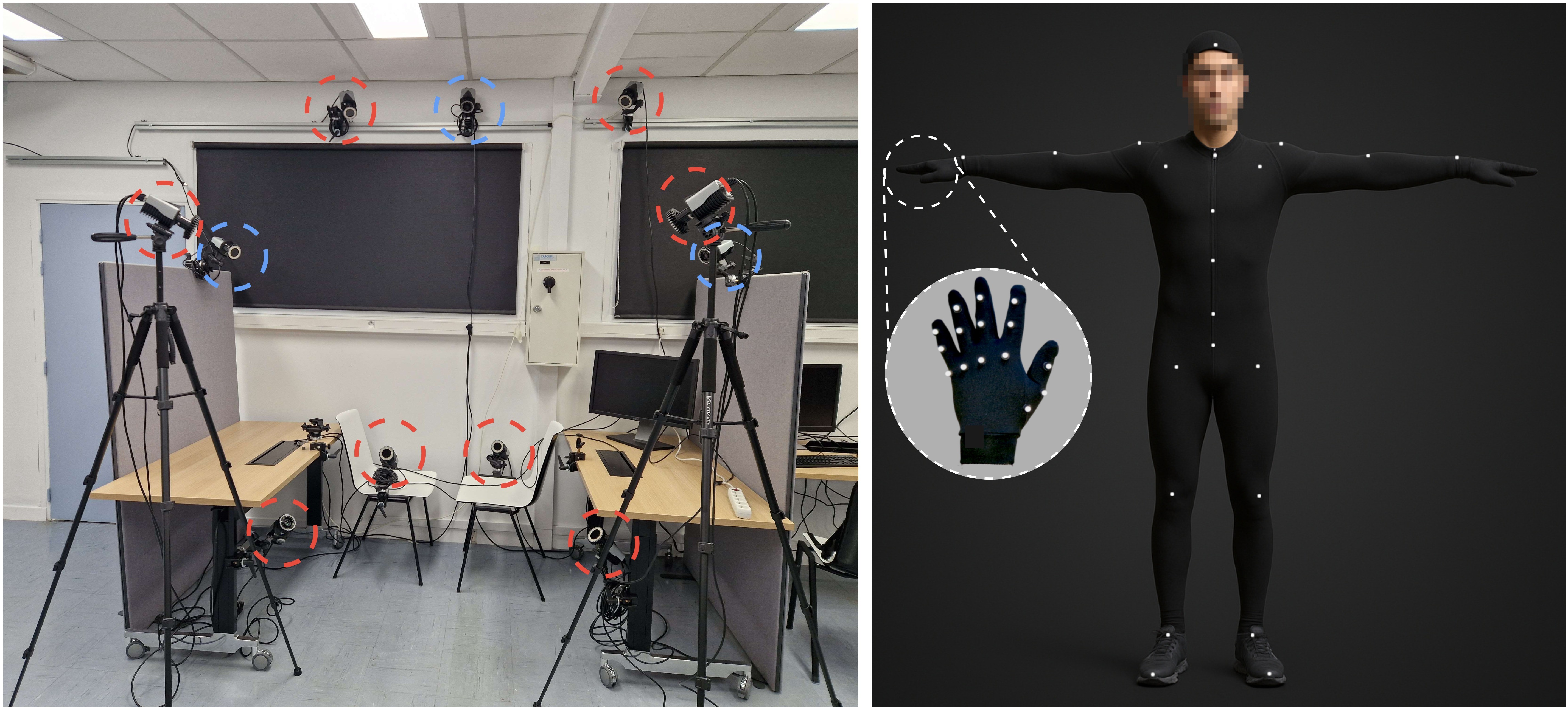}
    \vspace{-0.6cm}
    \caption{\textbf{Data Capturing Setup.} (Left) Dome setup, blue cameras capture RGB and markers and red cameras capture markers only, (Right) Whole-body reflective markers setup.}
    \label{fig:acquisition-setup}
    \vspace{-0.4cm}
\end{figure}

We use a high-precision Qualisys optical MoCap system
(Figure~\ref{fig:acquisition-setup}) to simultaneously capture
body and hand motion.

\paragraph{Mocap Setup.}  
Our setup (Figure~\ref{fig:acquisition-setup}) comprises 11 synchronised Qualisys Miqus M3 cameras operating at 120\,Hz, and covering a calibrated volume of $3\times3\times3$~m. The system provides a tracking accuracy of $\pm0.1$~mm for retroreflective markers. Of the 11 cameras, 8 are standard infrared (red cameras), while 3 are hybrid capturing both infrared and RGB (blue cameras). 
Six cameras are focused on the hands and five
cover the full body from elevated and lateral viewpoints.

\paragraph{Marker Configuration.}
Each subject is equipped with 52 retroreflective markers: 30 on the hands
and 22 on the body following SMPL+H (SMPL+MANO) model~\cite{loper2023smpl,romero2022embodied}.
To handle brief self-occlusions, we use redundant camera views and Qualisys gap-filling routines (polynomial, kinematic, relational), to ensure continuous marker trajectories.

\paragraph{Recording Protocol.}

We recruited 30 participants, with diverse hand sizes and morphologies, each performing a subset of the 84 predefined gesture classes.
Unimanual gestures were recorded with the left hand, right hand, and both hands, while inherently bimanual gestures were repeated three times, allowing natural variations in speed and trajectory to increase intra-class diversity. Participants were encouraged to perform gestures in their natural style, promoting realistic and diverse motion patterns.

Each recording session contains 10--30\,s clips, segmented into individual gesture instances using synchronized video. The 120\,Hz sampling rate captures fast and fine-grained finger motion.

\subsection{SMPL+H Fitting}
We fit raw marker trajectories to the SMPL+H model~\cite{loper2023smpl,romero2022embodied} using a three-stage kinematic optimization: (1) global orientation and translation, (2) full-body pose refinement, and (3) hand articulation refinement. The model parameters include body pose $\theta \in \mathbb{R}^{F \times N \times 3}$ with $F$ frames and $N=52$ joints, shape $\beta \in \mathbb{R}^{16}$ (initialized from subject height and weight~\cite{pujades2019virtual}), and translation $t \in \mathbb{R}^{F \times 3}$. Global orientation and translation are optimized using:

\begin{equation}
E_{\theta,t} =
\lambda_1 \frac{1}{N}\sum_{j\in\mathcal{J}}
\left|\mathbf{J}_j(\mathbb{M}(\theta,t))-\mathbf{g}_j\right|_2^2
+\lambda_2|\theta|_2^2,
\end{equation}

where $\mathbf{J}_j$ is the SMPL+H joint regressor, $\mathbb{M}$ the model, and $\mathbf{g}_j$ the corresponding MoCap keypoint. The first term enforces joint alignment, while the second regularizes the pose, with $\lambda_1=1$ and $\lambda_2=0.01$ following~\cite{xu2024inter}.

The fitted parameters are converted via forward kinematics~\cite{SMPL:2015,loper2023smpl} into joint 3D positions $\mathbf{P}\in\mathbb{R}^3$ and 6D rotations $\mathbf{R}\in\mathbb{R}^6$. Each motion sample $m\in\mathbb{R}^{F\times d}$ is represented as $(\mathbf{P}_b,\mathbf{P}_h,\mathbf{R}_b,\mathbf{R}_h)$, comprising the positions and rotations of 22 body joints and 30 hand joints ($d=468$).

\subsection{Data Annotation}
Building on prior hand-gesture taxonomies
\cite{zhang2018egogesture,moon2020interhand2,benitez2021ipn,de2017shrec},
we define 84 gesture classes spanning static, dynamic,
functional, and cultural/symbolic gestures. The complete taxonomy is
provided in the supplementary material.

\paragraph{Sequence-level descriptions.}
For each gesture class, we define semantic templates and refine them using (i) trajectory characteristics, (ii) hand configuration and finger articulation, and (iii) contextual details such as repetitions and palm orientation. We use Llama~\cite{touvron2023llama} to paraphrase and combine these attributes, increasing linguistic diversity while preserving semantic accuracy. Each sequence receives both \textit{coarse} descriptions (e.g., ``The left hand performs an OK sign'') and \textit{fine-grained} descriptions (e.g., ``The left index and thumb form a circle while the other fingers remain extended.'').

\paragraph{Frame-level descriptions.}
We generate per-frame annotations of finger bending, inter-finger distances, thumb--finger contacts, and palm orientation. These are automatically derived using anatomically informed heuristic and manually validated thresholds; e.g., an ``index finger extended'' state is identified when its PIP angle is below $20^\circ$. The resulting structured captions describe individual finger states and overall hand shape.

\begin{figure}[t]
    \centering
    \includegraphics[width=.9\columnwidth]{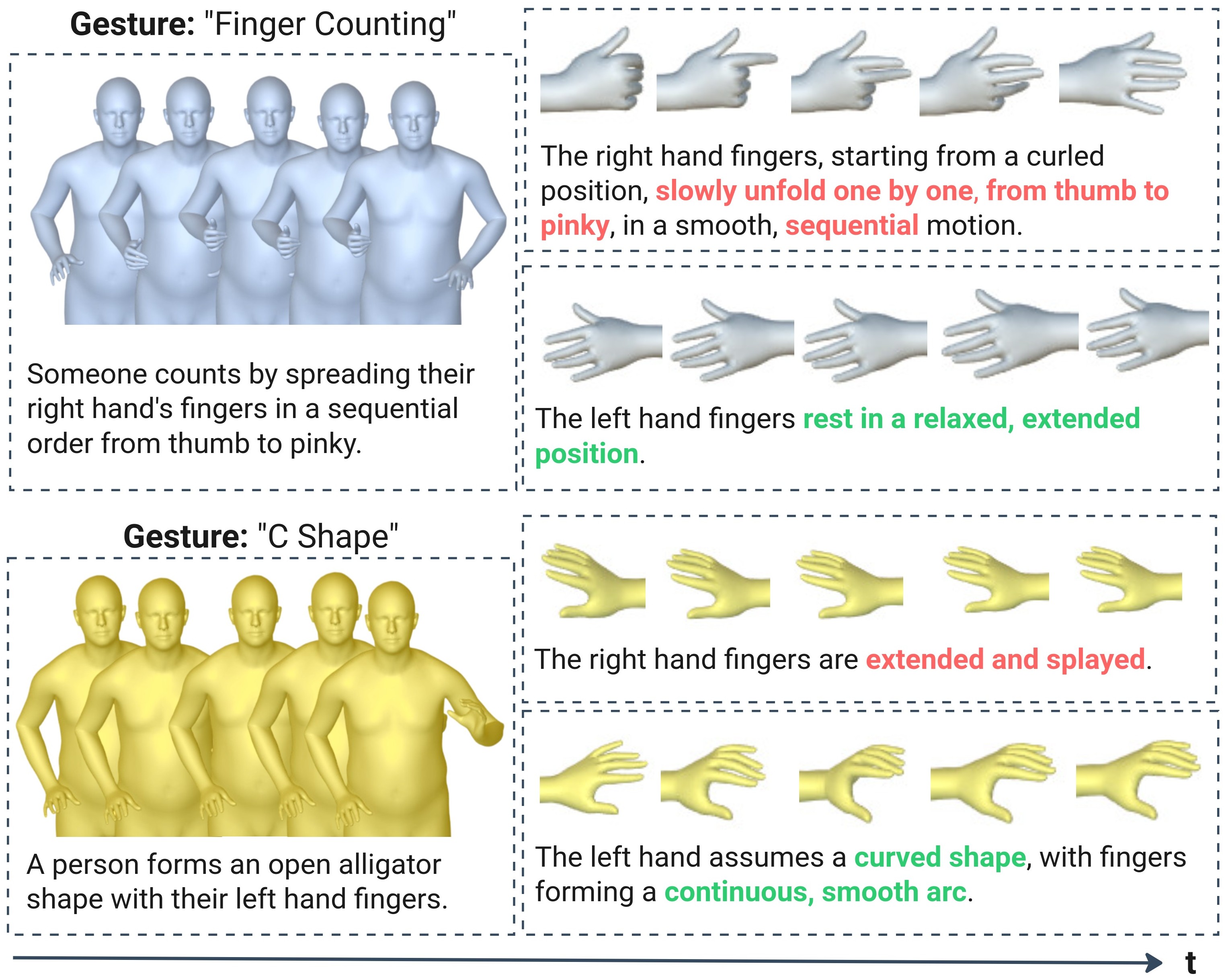}
    \vspace{-0.3cm}
    \caption{Representative frames from the HandsInMotion dataset. Each sequence is annotated with the gesture category, a high-level description, and a fine-grained hand description.}
    \label{fig:samples_illustration}
    \vspace{-0.4cm}
\end{figure}
\section{Method}
\label{sec:method}
We present a framework for text- and body-conditioned hand motion synthesis, combining (i) training-time anatomical perturbation and (ii) a finger-aware denoiser.

\begin{figure*}[t]
    \centering
    \includegraphics[width=.95\textwidth]{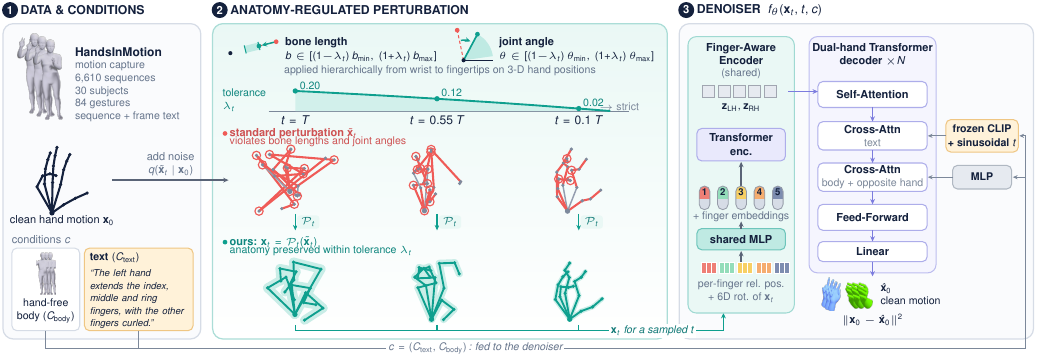}
    \vspace{-0.4cm}\caption{\textbf{Anatomy-guided hand motion diffusion.} Standard Gaussian perturbation $\tilde{\mathbf{x}}_t$ breaks hand anatomy, whereas our timestep-dependent projection $\mathcal{P}_t$ keeps bone lengths and joint angles within a tolerance $\lambda_t$ shrinking as $t \to 0$ (schematic skeletons). The denoiser $f_\theta$, with a shared Finger-Aware Encoder and a dual-hand Transformer decoder, predicts $\hat{\mathbf{x}}_0$ from $\mathbf{x}_t$, $t$ and text and body conditions $c$.}
    \label{fig:approach_illustration}
    \vspace{-0.4cm}
\end{figure*}

\subsection{Diffusion Model Formulation}
\label{sec:diffusion}

We generate bimanual hand motion sequences
$\mathbf{x}_0\in\mathbb{R}^{F\times d_h}$, where $F$ denotes the number of frames and $d_h$ is the dimensionality of the hand-motion representation defined in Section~\ref{sec:dataset} ($d_h=270$). Each sequence is conditioned on text
$\mathbf{C}_{\text{text}}$ and hand-free body motion
$\mathbf{C}_{\text{body}}$, denoted jointly by $\mathbf{c}$.

We build on DDPM~\cite{ho2020denoising}. Given a variance schedule
$\{\beta_t\}_{t=1}^T$, let $\alpha_t=1-\beta_t$ and
$\bar{\alpha}_t=\prod_{s=1}^t\alpha_s$. The standard Gaussian perturbation is:
\begin{equation}
\tilde{\mathbf{x}}_t
=
\sqrt{\bar{\alpha}_t}\mathbf{x}_0
+
\sqrt{1-\bar{\alpha}_t}\boldsymbol{\epsilon},
\qquad
\boldsymbol{\epsilon}\sim\mathcal{N}(\mathbf{0},\mathbf{I}).
\label{eq:standard_forward}
\end{equation}

Rather than modifying this diffusion process, we introduce anatomical priors through a training-time projection:
\begin{equation}
\mathbf{x}_t
=
\mathcal{P}_t(\tilde{\mathbf{x}}_t),
\label{eq:constrained_training_sample}
\end{equation}
where $\mathcal{P}_t$ is the timestep-dependent anatomical operator described in Section~\ref{sec:anatomical}, and
acts only on 3D hand positions, leaving rotations unchanged. The
standard DDPM reverse process is retained at inference.

Following~\cite{tevet2022human}, we predict clean motion directly, 
$\hat{\mathbf{x}}_0
=
f_{\theta}(\mathbf{x}_t,t,\mathbf{c}),$
with the reconstruction objective:
\begin{equation}
\mathcal{L}_{\mathrm{simple}}
=
\mathbb{E}_{\mathbf{x}_0,\mathbf{c},t}
\left[
\left\|
\mathbf{x}_0-
f_{\theta}(\mathbf{x}_t,t,\mathbf{c})
\right\|_2^2
\right].
\label{eq:simple_loss}
\end{equation}

\subsection{Anatomically Regulated Perturbation}
\label{sec:anatomical}

Standard diffusion perturbs motion dimensions independently and does not explicitly preserve hand kinematics. We therefore introduce an anatomical projection that regulates noisy hand positions using bone-length and joint-angle constraints.
Unlike post-processing methods that correct generated samples after denoising, our projection is applied to noisy training states, encouraging the denoiser to recover clean motion from anatomically plausible perturbations.

\paragraph{Kinematic constraints.}
We represent each hand as a kinematic tree rooted at the wrist. Let $\pi(j)$ denote the parent of joint $j$ and $\mathcal{C}(j)$ its children. For each parent--child pair, we define the bone vector and length as
\begin{equation}
\mathbf{v}^{(j)}
=\mathbf{p}^{(j)}-\mathbf{p}^{(\pi(j))},
\qquad
b^{(j)}=\|\mathbf{v}^{(j)}\|_2.
\label{eq:bone_length}
\end{equation}
For each joint, we estimate the empirical bone-length interval $B^{(j)}=[b_{\min}^{(j)},b_{\max}^{(j)}]$ from the training data. Similarly, local joint angles are constrained to empirical intervals. For a joint $j$ and child $k$, we define
$\Theta^{(j,k)}
=[\theta_{\min}^{(j,k)},\theta_{\max}^{(j,k)}].
$
Thus, we characterize anatomical feasibility using edge-wise bone-length and local joint-angle constraints.

\paragraph{Timestep-dependent tolerance.}
Because highly noisy samples can deviate substantially from the clean data manifold, we gradually relax the anatomical ranges according to a timestep-dependent tolerance $\lambda_t$. For bone lengths, the relaxed interval is:
\begin{equation}
B_t^{(j)}
=
\left[
(1-\lambda_t)b_{\min}^{(j)},~
(1+\lambda_t)b_{\max}^{(j)}
\right],
\label{eq:relaxed_bone_range}
\end{equation}
and similarly for joint angles,
\begin{equation}
\Theta_t^{(j,k)}
=
\left[
(1-\lambda_t)\theta_{\min}^{(j,k)},~
(1+\lambda_t)\theta_{\max}^{(j,k)}
\right],
\label{eq:relaxed_angle_range}
\end{equation}
Where:
\begin{equation}
\lambda_t = L \left( \frac{1 - \exp\!\bigl(-\gamma \frac{t}{T}\bigr)}{1 - \exp(-\gamma)} \right),
\end{equation}
$L$ is the maximum tolerance, and $\gamma$ is the decay rate. 
The tolerance decreases toward the clean-motion regime, yielding increasingly strict anatomical regulation as denoising progresses.

\paragraph{Hierarchical projection.}
Given provisional noisy positions $\tilde{\mathbf P}_t$, we first regulate each parent--child distance by projecting the current bone length onto its feasible interval:
\begin{equation}
b_t^{(j)}
=
\operatorname{clip}
\left(
\tilde b_t^{(j)},
B_t^{(j)}
\right),
\label{eq:length_projection}
\end{equation}
where
$
\tilde b_t^{(j)}
=
\|
\tilde{\mathbf p}^{(j)}_t-\tilde{\mathbf p}_{t}^{\pi(j)}
\|_2.
$
The corresponding child position is updated while preserving the bone direction:
\begin{equation}
\mathbf{p}_t^{(j)}
=
\tilde{\mathbf p}_t^{\pi(j)}
+
\frac{b_t^{(j)}}
{\max(\tilde b_t^{(j)},\varepsilon)}
\left(
\tilde{\mathbf p}_t^{(j)}-\tilde{\mathbf p}_t^{\pi(j)}
\right).
\label{eq:position_projection}
\end{equation}

We then regulate local joint articulation by projecting the joint configuration toward the feasible angular interval $\Theta_t^{(j,k)}$. Specifically, for each parent--joint--child triplet, the joint position is adjusted while preserving the corresponding bone lengths, such that:
\begin{equation}
\theta_t^{(j,k)}
=
\operatorname{clip}
\left(
\tilde\theta_t^{(j,k)},
\Theta_t^{(j,k)}
\right).
\label{eq:angle_projection}
\end{equation}
The projection proceeds hierarchically from wrist to fingertips, clipping each joint angle to its valid range and rotating the child bone accordingly while preserving its length. Further implementation details of the angular projection are provided in the supplementary material.

The anatomical operator is applied to the 3D hand positions, while the noisy 6D rotations are retained:
\begin{equation}
\mathbf{x}_t
=
\left[
\mathcal{P}_t(\tilde{\mathbf P}_t),
\tilde{\mathbf R}_t
\right].
\label{eq:position_rotation_recombine}
\end{equation}

Importantly, $\mathcal{P}_t$ is a training-time perturbation operator rather than a modification of the analytical DDPM posterior. We therefore retain the standard DDPM reverse process during inference, without anatomical post-processing.

\subsection{Denoiser Architecture}
\label{sec:denoiser}
The denoiser $f_\theta$ is a transformer encoder-decoder that predicts clean bimanual hand motion from $\mathbf{x}_t$, timestep $t$, and text/body conditions (Figure~\ref{fig:approach_illustration}).

\paragraph{Input factorization.}
The noisy motion is decomposed into hand-free body motion and left/right hand streams,
$\mathbf{M}_{\mathrm{body}}$, $\mathbf{M}_{\mathrm{LH}}$, and $\mathbf{M}_{\mathrm{RH}}$.
The body serves as a conditioning signal, while the two hand streams are processed independently but later interact through the decoder. We use separate hand-specific text prompts
$\mathbf{C}_{\mathrm{text}}^{\mathrm{LH}}$ and
$\mathbf{C}_{\mathrm{text}}^{\mathrm{RH}}$.

\paragraph{Finger-Aware Encoder.}
Each hand is processed by a shared Finger-Aware Encoder (FAE). For each finger, relative 3D joint positions and 6D rotations are concatenated and mapped to a multi-dimensional embedding by a shared two-layer MLP. Learnable finger embeddings distinguish the five fingers, whose tokens are then processed by a two-layer Transformer encoder to capture inter-finger dependencies. The shared FAE produces $\mathbf{z}_{\mathrm{LH}},\mathbf{z}_{\mathrm{RH}}\in\mathbb{R}^{F\times d_z}$.

\paragraph{Body and text conditioning.}
Body motion is projected to the decoder space using an MLP. For each hand $h$, its text description is encoded using frozen CLIP ViT-L/14~\cite{radford2021learning}, combined with a sinusoidal timestep embedding, and projected to the decoder dimension.

\paragraph{Transformer decoder.}
The decoder contains multiple layers, with separate hidden sequences for both hands. Each layer applies (i) temporal self-attention for intra-hand dependencies, (ii) text cross-attention for hand-specific semantic guidance, and (iii) body and opposite-hand cross-attention for coordinated motion. For hand $h$, the latter uses the body features and previous-layer features of the opposite hand as keys and values. A final linear layer maps each hand representation to the motion space, yielding $\hat{\mathbf{M}}_{\mathrm{LH}}$ and $\hat{\mathbf{M}}_{\mathrm{RH}}$, which are concatenated into $\hat{\mathbf{x}}_0$.

\paragraph{Training and inference.}
The denoiser is trained end-to-end with an L2 reconstruction objective.
During training, $t$ is sampled and $\mathbf{x}_t$ is generated using the Gaussian perturbation and anatomical operator defined above. At inference, $\mathbf{x}_T\sim\mathcal{N}(\mathbf{0},\mathbf{I})$ is iteratively denoised using the standard DDPM reverse process, without anatomical projection or post-processing.

\section{Experiments}
\label{sec:experiments}

\subsection{Experimental Setup}
We split HandsInMotion subject-wise into 70\% training (4,627), 20\% testing (1,328), 10\% validation (655) samples.

We use 4-layer FAE and 8-layer decoder, both with $d_z=512$ latent dimensions and 4/8 attention heads, respectively.
Text is encoded using frozen CLIP ViT-L/14. We use 1,000 diffusion steps and 150-frame sequences.
Longer sequences are randomly cropped, while shorter ones are zero-padded and masked during self-attention. 
We train with AdamW ($\mathrm{lr}=10^{-4}$, batch size $=32$). For anatomical guidance, we set the maximum tolerance to $L=0.2$ and the decay rate to $\gamma=0.5$. 
Training takes ~3 days on a single RTX 6000 Ada.

\subsection{Datasets}
\label{subsec:datasets}

We evaluate on our proposed HandsInMotion dataset and the publicly available BOTH57M benchmark~\cite{zhang2024both2hands}.

\paragraph{BOTH57M.}
BOTH57M~\cite{zhang2024both2hands} provides paired body and bimanual motion data comprising 1,384 motion clips, with three finger-level textual annotations per motion clip. We follow the official training split for evaluation.

\subsection{Evaluation Metrics}
\label{subsec:metrics}

Following prior work~\cite{guo2022generating,tevet2022human,zhang2024both2hands,zhang2024motiondiffuse,jiang2023motiongpt}, we report R-Precision, Fréchet Inception Distance (FID), Multi-Modal Distance (MM-Dist), Diversity, and Multi-Modality (MModality).
Metrics are computed in a shared text--motion embedding space using a dual encoder contrastively trained on HandsInMotion (details in the Supplementary Material); both encoders output unit-norm vectors.

\begin{table*}[t]
\fontsize{8pt}{8pt}\selectfont
\centering
\addtolength{\tabcolsep}{-0.55em}
    \begin{tabular}{llccccccc}
    \toprule
        \textbf{Dataset} & \textbf{Methods} & 
        \multicolumn{3}{c}{\textbf{R Precision} $\uparrow$} & 
        \textbf{FID} $\downarrow$ & 
        \textbf{MM-Dist} $\downarrow$ & 
        \textbf{Diversity} $\rightarrow$ & 
        \textbf{MModality} $\uparrow$ \\
        \cmidrule(lr){3-5}
         & & \textbf{Top1} & \textbf{Top2} & \textbf{Top3} & & & & \\
        \midrule
        \multirow{8}{*}{\rotatebox[origin=c]{90}{\textbf{HandsInMotion}}} & Real motions & 0.714$^{\pm.011}$ & 0.847$^{\pm.011}$ & 0.892$^{\pm.011}$ & 0.149$^{\pm.010}$ & 0.862$^{\pm.007}$ & 3.777$^{\pm.033}$ & - \\
        \cmidrule(lr){2-9}
        & T2M-GPT \cite{zhang2023generating} & 0.585$^{\pm.010}$ & 0.708$^{\pm.008}$ & 0.761$^{\pm.007}$ & 0.394$^{\pm.011}$ & 0.965$^{\pm.006}$ & 3.681$^{\pm.061}$ & 1.197$^{\pm.045}$ \\
        & MDM \cite{tevet2022human} & \best\textbf{0.665}$^{\pm.010}$ & \best\textbf{0.817}$^{\pm.007}$ & \best\textbf{0.867}$^{\pm .007}$ & \sbest\textbf{0.207}$^{\pm.014}$ & \best\textbf{0.837}$^{\pm.011}$ & 3.021$^{\pm.059}$ & \best\textbf{1.264}$^{\pm.043}$ \\
        & T2M \cite{guo2022generating} & 0.484$^{\pm.008}$ & 0.632$^{\pm.008}$ & 0.706$^{\pm.008}$ & 0.428$^{\pm.015}$ & 1.061$^{\pm.007}$ & 3.635$^{\pm.057}$ & 1.175$^{\pm.055}$ \\
        & MotionDiffuse \cite{zhang2024motiondiffuse} & 0.447$^{\pm.012}$ & 0.596$^{\pm.015}$ & 0.676$^{\pm.012}$ & 0.324$^{\pm.007}$ & 0.971$^{\pm.008}$ & 3.931$^{\pm.041}$ & 1.210$^{\pm.058}$ \\
        & B2H \cite{zhang2024both2hands} & \sbest\textbf{0.638}$^{\pm.008}$ & \sbest\textbf{0.779}$^{\pm.006}$ & \sbest\textbf{0.836}$^{\pm.004}$ & 0.328$^{\pm.007}$ & 0.918$^{\pm.006}$ & \best\textbf{3.777}$^{\pm.033}$ & \sbest\textbf{1.240}$^{\pm.105}$ \\
        \cmidrule(lr){2-9}
        & Ours & 0.611$^{\pm.010}$ & 0.752$^{\pm.011}$ & 0.801$^{\pm.003}$ & \best\textbf{0.193}$^{\pm.011}$ & \sbest\textbf{0.901}$^{\pm.009}$ & \sbest\textbf{3.682}$^{\pm.045}$ & 1.231$^{\pm.063}$ \\
        \midrule
        \midrule
        \multirow{8}{*}{\rotatebox[origin=c]{90}{\textbf{BOTH57M}}} & 
        Real motions  & 0.114$^{\pm.012}$ & 0.224$^{\pm.026}$ & 0.365$^{\pm.030}$ & 0.956$^{\pm.024}$ & 1.089$^{\pm.012}$ & 2.569$^{\pm.075}$ & -\\
        \cmidrule(lr){2-9}
         & T2M-GPT \cite{zhang2023generating} & \best\textbf{0.115}$^{\pm.011}$ & 0.211$^{\pm.014}$ & 0.284$^{\pm.020}$ &  \sbest\textbf{0.966}$^{\pm.022}$ & 1.103$^{\pm.011}$ & 2.894$^{\pm.073}$ & 1.161$^{\pm.100}$ \\
        & MDM \cite{tevet2022human}  & 0.100$^{\pm.004}$ & 0.197$^{\pm.016}$ & \sbest\textbf{0.292}$^{\pm.024}$ & 1.067$^{\pm.028}$ & 1.148$^{\pm.012}$ & \sbest\textbf{2.600}$^{\pm.041}$ & 1.271$^{\pm.086}$  \\
        & T2M \cite{guo2022generating} & 0.098$^{\pm.008}$ & 0.197$^{\pm.012}$ & 0.277$^{\pm.020}$ & 0.989$^{\pm.018}$ & 1.100$^{\pm.011}$ & 2.857$^{\pm.089}$ & 1.181$^{\pm.178}$ \\
        & MotionDiffuse \cite{zhang2024motiondiffuse} & 0.083$^{\pm.009}$ & 0.165$^{\pm.011}$ & 0.261$^{\pm.020}$  & 0.979$^{\pm.016}$ & 1.103$^{\pm.008}$ & 2.411$^{\pm.058}$ & 1.175$^{\pm.097}$ \\
        & B2H \cite{zhang2024both2hands} & 0.112$^{\pm.013}$ & \best\textbf{0.227}$^{\pm.020}$ & \best\textbf{0.348}$^{\pm.028}$  & 0.994$^{\pm.023}$ & \sbest\textbf{1.102}$^{\pm.012}$ & \best\textbf{2.544}$^{\pm.090}$ & \sbest\textbf{1.305}$^{\pm.034}$ \\
        \cmidrule(lr){2-9}
        & Ours & \sbest\textbf{0.113}$^{\pm.006}$ & \sbest\textbf{0.223}$^{\pm.020}$ & 0.291$^{\pm.029}$ & \best\textbf{0.957}$^{\pm.023}$ & \best\textbf{1.091}$^{\pm.010}$ & 2.440$^{\pm.032}$ & \best\textbf{1.311}$^{\pm.060}$ \\
        \bottomrule
    \end{tabular}
    \vspace{-0.1cm}
    \caption{Quantitative comparison on the \textbf{HandsInMotion} (top) and \textbf{BOTH57M} (bottom) test sets. 
    }
\label{tab:quantitative}
    \vspace{-0.3cm}
\end{table*}

\subsection{Generative Quality Evaluation}
\label{sec:exp_textbody}

We evaluate fine-grained \textbf{bimanual hand motion generation} conditioned jointly on natural language and body motion, with hands masked from the input body sequence.

We compare against five representative text-to-motion methods: \textbf{T2M}~\cite{guo2022generating}, \textbf{T2M-GPT}~\cite{zhang2023generating}, \textbf{MDM}~\cite{tevet2022human}, \textbf{MotionDiffuse}~\cite{zhang2024motiondiffuse}, and the hand-specific \textbf{Both2Hands (B2H)}~\cite{zhang2024both2hands}. 
Except B2H, baselines are adapted to dual conditioning using a dedicated body-motion encoder.
All models are retrained from scratch under identical settings. In all tables, $\uparrow/\downarrow$ denote higher/lower is better, $\rightarrow$ closer to real motions is better; \textcolor{green!80}{green} and \textcolor{orange!80}{orange} indicate the best and second-best results.

\paragraph{Quantitative results.}
For text--motion alignment (Table~\ref{tab:quantitative}), on \textbf{HandsInMotion}, we achieve the \textbf{lowest FID (0.193)}, together with strong R-Precision (0.611) and high Diversity. On \textbf{BOTH57M}, our method again obtains the \textbf{best FID (0.957)} and lowest MM-Dist, while achieving R-Precision comparable to the strongest baselines. 
The slightly lower retrieval performance can be attributed to the anatomical regularization, which may restrict articulations outside the learned biomechanical ranges.
This trade-off is favorable for applications prioritizing anatomically plausible motion, as further supported by the anatomical evaluation in Section~\ref{subsec:anatomical_eval}.

\paragraph{Qualitative results.}
\begin{figure*}[t]
\centering
    \includegraphics[width=.8\linewidth]{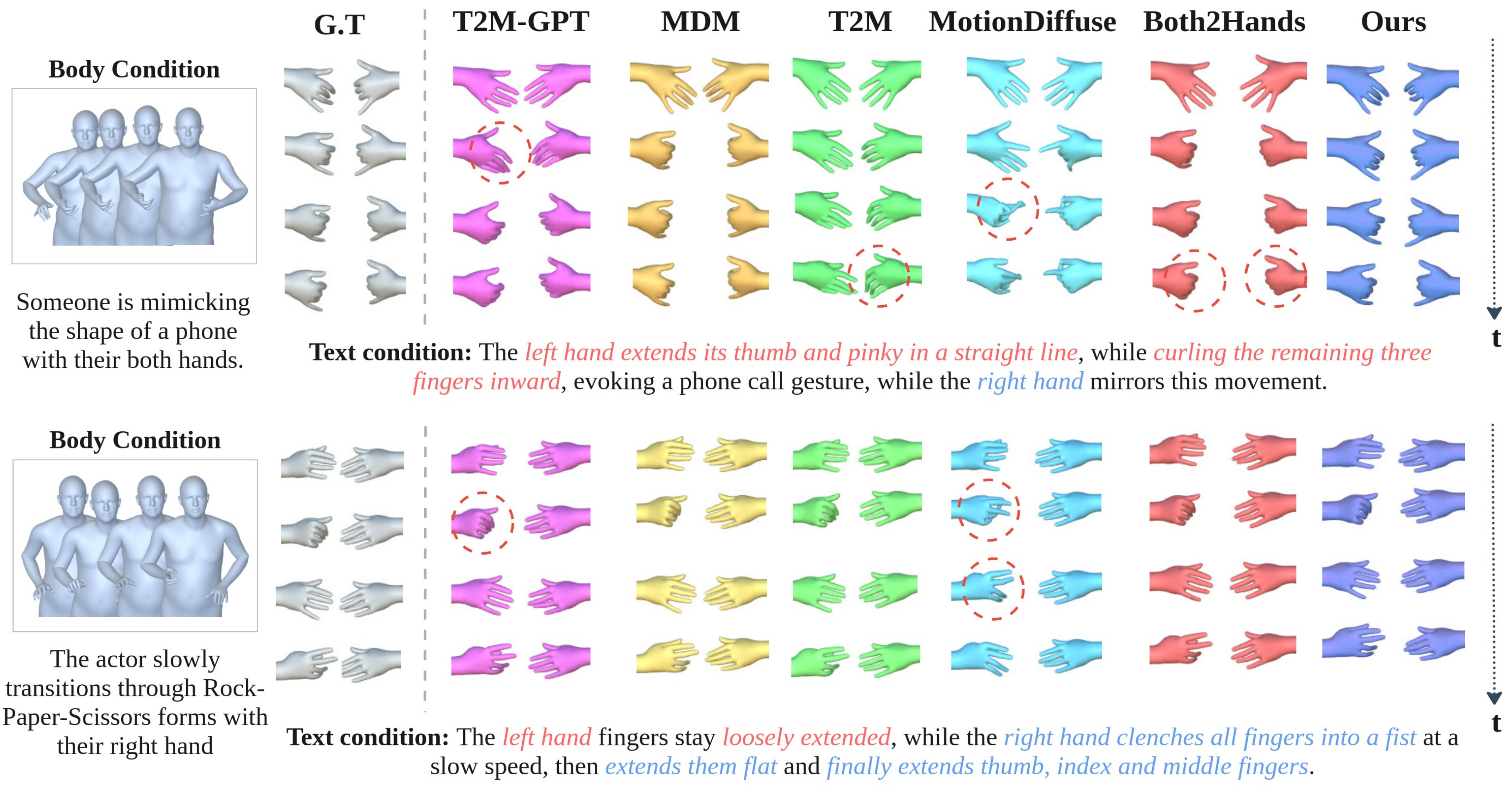}
    \vspace{-0.2cm}
    \captionof{figure}{
        \textbf{Qualitative comparisons on HandsInMotion.} Methods are conditioned on text (bottom) and body motion without hands (left); frames progress from top to bottom.
    }
    \label{fig:qual_results-hands}
    \vspace{-0.5cm}
\end{figure*}

Figure~\ref{fig:qual_results-hands} presents representative comparisons on HandsInMotion. 
T2M and MotionDiffuse often produce rigid or incomplete finger articulation, while T2M-GPT may miss inter-hand coordination. MDM and B2H generate more coherent gestures but still exhibit finger or timing errors.
In contrast, our method produces smoother, anatomically plausible transitions with better finger articulation and bimanual coordination.
For example, in the ``phone gesture'' sequence, it captures thumb--pinky configuration and corresponding left--right coordination. In the ``counting'' example, it reproduces progressive finger unfolding with consistent temporal evolution.

\subsection{Anatomical Evaluation}
\label{subsec:anatomical_eval}

To rigorously assess the anatomical plausibility of the generated hand motions, we evaluate the results using three key metrics adapted from \cite{spurr2020weakly}: \textit{Bones Length}, \textit{Joint Angles}, and the structural integrity of the \textit{Root Bones}, captured through both \textit{Curvature} and \textit{angular distance}.
Comprehensive details and formal mathematical definitions are available in the supplementary material.

\noindent\textbf{Bone Length (BL).}
We measure violations of empirically valid bone-length ranges.

\noindent\textbf{Root Bones (Curvature and $\phi$).}
We measure palm structural integrity through the curvature of the root-bone mesh and angular distances between consecutive root bones, penalizing deviations from anatomically valid configurations.

\noindent\textbf{Joint Angles (JA).}
We evaluate finger flexion and abduction while accounting for their interdependencies~\cite{cobos2008efficient}. Following~\cite{spurr2020weakly}, valid configurations are represented as convex hulls in joint-angle space, and deviations outside these regions are penalized.

\begin{figure}[t]
    \centering
    \includegraphics[width=.9\columnwidth]{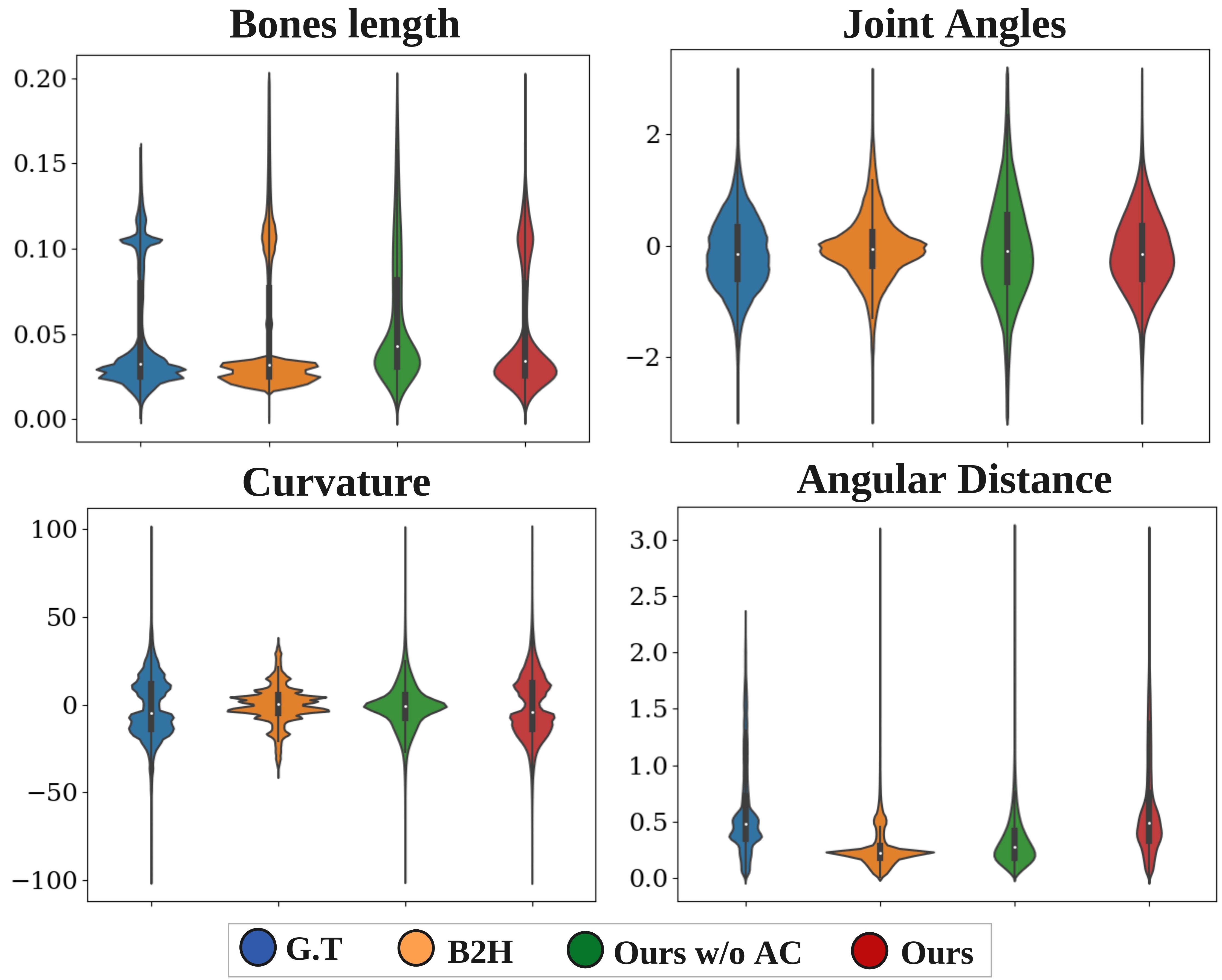}
    \vspace{-0.2cm}
    \caption{\textbf{Distribution of anatomical metrics} on the HandsInMotion test set. Our full model most closely matches the ground-truth.}
    \label{fig:anatomical_distribution}
    \vspace{-0.2cm}
\end{figure}

We compare against B2H, the only domain-specific baseline, and report the mean and standard deviation of each anatomical error. As shown in Table~\ref{tab:biomech_comparison}, our method improves joint-angle and palm-structure metrics while maintaining comparable bone-length validity. The largest gains are observed in palm-structure consistency.
Figure~\ref{fig:anatomical_distribution} further compares the distributions of the ground truth (G.T.), B2H, our model without anatomical constraints (Ours w/o AC), and our full model. Anatomical guidance consistently brings the generated distributions closer to the ground truth. For example, curvature error decreases by 37\%, from 14.62 to 9.16, indicating improved palm structural plausibility. These results demonstrate that training with anatomical priors improves the geometric consistency of generated hands.

\begin{table}[t]
    \fontsize{8pt}{8pt}\selectfont
    \centering
    \begin{tabular}{lcccc}
        \toprule
        \textbf{Method} & \textbf{BL $\downarrow$} & \textbf{JA (loss) $\downarrow$} & $\mathbf{C}$ $\downarrow$ & $\mathbf{\phi}$ $\downarrow$ \\
        \midrule
        B2H~\cite{zhang2024both2hands}  & \best\textbf{0.37}$^{\pm .01}$ & 0.75$^{\pm .04}$ & 14.62$^{\pm .03}$ & 0.41$^{\pm .02}$ \\
        \midrule
        \textbf{Ours w/o AC} & 0.38$^{\pm .04}$ & 0.072$^{\pm .01}$ & 14.78$^{\pm .07}$ & 0.33$^{\pm .01}$ \\ 
        \textbf{Ours} & \best\textbf{0.37}$^{\pm .02}$ & \best\textbf{0.068}$^{\pm .01}$ & \best\textbf{9.16}$^{\pm .13}$ & \best\textbf{0.27}$^{\pm .01}$ \\
        \bottomrule
    \end{tabular}
    \vspace{-0.2cm}
    \caption{Anatomical evaluation on the HandsInMotion test set.}
    \label{tab:biomech_comparison}
    \vspace{-0.2cm}
\end{table}

\subsection{Ablation Studies}
We ablate anatomical constraints and FAE on BOTH57M; cross-dataset results are in the Supplementary Material.

\noindent\textbf{Anatomical Constraint Guidance (AC).}
Removing AC (\textit{w/o AC}) increases FID and slightly reduces R-Precision, 
indicating improved motion quality and semantic consistency from anatomical regularization.

\noindent\textbf{Finger-Aware Encoder (FAE).}
Replacing FAE with a linear projection (\textit{w/o FAE}) degrades R-Precision and FID, demonstrating the benefit of explicitly modeling finger kinematics and inter-finger dependencies.

\begin{table}[t]
    \fontsize{8pt}{8pt}\selectfont
    \centering
    \addtolength{\tabcolsep}{-0.42em}
    \begin{tabular}{lcccc}
        \toprule
        \textbf{Method} & 
        \textbf{R-Precision}$\uparrow$ & 
        \textbf{FID}$\downarrow$ & 
        \textbf{Diversity}$\rightarrow$ & 
        \textbf{MModality}$\uparrow$ \\
        \midrule
        Real motions & 0.114$^{\pm .005}$ & 0.956$^{\pm .024}$ & 2.569$^{\pm .075}$ & - \\
        \midrule
        Ours \textit{w/o FAE} & 0.105$^{\pm .002}$ & 0.971$^{\pm .032}$ & 2.497$^{\pm .052}$ & 1.286$^{\pm .088}$ \\
        Ours \textit{w/o AC} & 0.111$^{\pm .037}$ & 0.985$^{\pm .067}$ & 2.509$^{\pm .013}$ & 1.285$^{\pm .060}$\\
        \textbf{Ours (full)} & \best\textbf{0.113}$^{\pm .006}$ & \best\textbf{0.957}$^{\pm .023}$ & \best\textbf{2.440}$^{\pm .032}$ & \best\textbf{1.311}$^{\pm .060}$\\
        \bottomrule
    \end{tabular}
    \vspace{-0.2cm}
    \caption{Ablation study of anatomical constraints (AC) and FAE.}
    \label{tab:ablation_study}
    \vspace{-0.5cm}
\end{table}

\subsection{Failure Cases}
\label{sec:failure}

\begin{figure}[t]
    \centering
    \includegraphics[width=.9\linewidth]{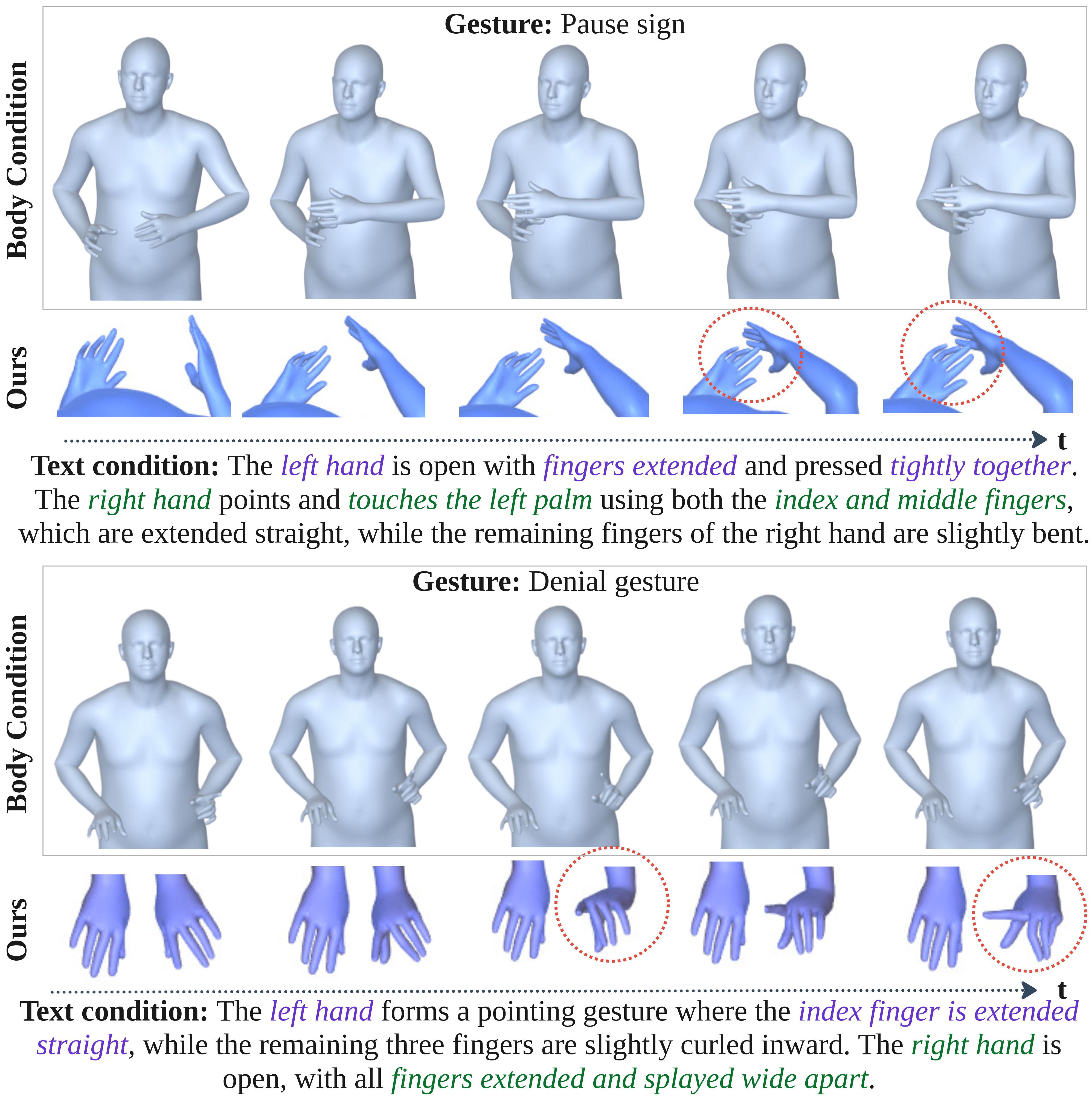}
    \vspace{-0.2cm}
    \caption{\textbf{Failure cases.} \textbf{Top:} floating or interpenetrating hands during contact. \textbf{Bottom:} hand--arm lag during rapid body motion.}
    \label{fig:failure_cases}
    \vspace{-0.5cm}
\end{figure}

Despite strong performance, our method exhibits two recurring failure modes, shown in Figure~\ref{fig:failure_cases}.

\paragraph{Hand--hand contact.}
For contact gestures, such as clasping or fingertip touching, the model may produce floating hands or interpenetration. Explicit contact and collision constraints could 
improve interactions realism~\cite{lee2024interhandgen,lin2025handdiffuse,zhang2026handx}.

\paragraph{Fast body motion.}
During rapid arm movements, hands may lag behind the body despite following the text prompt, producing detached or unnaturally twisted poses.

\section{Conclusion}
\label{sec:conclusion}
We presented HandsInMotion, a dataset and diffusion framework for text- and body-conditioned bimanual 3D hand motion synthesis. The dataset provides high-resolution hand motion with sequence- and frame-level language annotations while preserving whole-body context. Building on this resource, 
our anatomy-guided diffusion model incorporates kinematic priors into training perturbation, enabling anatomical regulation without post-hoc correction.
Experiments on HandsInMotion and BOTH57M demonstrate improved anatomical consistency and motion quality with competitive text--motion alignment.

\noindent\textbf{Limitations and Future Work.} 
Our anatomical modeling focuses on geometric and joint-level constraints and does not capture muscle dynamics, contact forces, or object interactions, limiting physical realism in complex manipulation.
Moreover, the current priors are derived from population-level motion statistics and may not fully capture subject-specific anatomical variation. 
Future work could incorporate physics- and subject-aware priors, as well as explicit contact and collision modeling.
Finally, automatic metrics only partially capture fine-grained articulation; larger-scale perceptual and expert evaluations on diverse in-the-wild interactions would provide stronger validation.\\

\noindent\textbf{Acknowledgment.} This work was supported by the CrossTechXperience (CTX) project under the Interreg France–Wallonie–Vlaanderen program, co-funded by the European Union.
{
    \small
    \bibliographystyle{ieeenat_fullname}
    \bibliography{main}
}

\end{document}